\documentclass[10pt,twocolumn,letterpaper]{article}

\usepackage{cvpr}              
\usepackage{dblfloatfix}
\usepackage{cuted}
\usepackage{caption}
\usepackage{float}   

\definecolor{cvprblue}{rgb}{0.21,0.49,0.74}
\usepackage[pagebackref,breaklinks,colorlinks,allcolors=cvprblue]{hyperref}

\def\paperID{6239} 
\def\confName{CVPR}
\def\confYear{2026}

\title{What Makes a Good Activation Function for Continual Learning?}

\author{
\begin{tabular}{ccc}
Étienne Künzel & Achref Jaziri & Visvanathan Ramesh \\
Goethe University & Goethe University & Goethe University \\
Frankfurt am Main, Germany & Frankfurt am Main, Germany & Frankfurt am Main, Germany \\
{\tt\small s0819523@stud.uni-frankfurt.de} &
{\tt\small Jaziri@em.uni-frankfurt.de} &
{\tt\small vramesh@em.uni-frankfurt.de}
\end{tabular}
}

\begin{document}
\maketitle
\begin{abstract}
Continual learning (CL) requires neural networks to learn new tasks without catastrophically forgetting what they’ve learned before. Recent studies show that activation functions (AFs) can help preserve plasticity, but plasticity alone doesn’t prevent previously acquired knowledge from being overwritten. In this work, we show that AFs can to an extent intrinsically regulate both stability and plasticity. We  discuss three desirable properties of activation functions, examine how they shape the stability–plasticity trade-off. Building on these findings, we propose SZA, a novel activation function that combines symmetry, zero encoding, and value annealing, and help mitigate the stability-plasticity tradeoff. We evaluate SZA on three incremental learning benchmarks and find that it consistently improves knowledge retention without slowing adaptation, achieving better relative stability than standard and state-of-the-art AFs. Further analyses of representational dynamics and training costs show that our proposed activation design provides stable preactivations and low overhead compared with more adaptive AFs. More broadly, our results establish AF design as a promising direction to addressing the stability–plasticity dilemma. 

\end{abstract}

\section{Introduction}
\label{sec:intro}

AI systems  increasingly operate in dynamic environments characterized by evolving data distributions. And as Machine Learning Models become more integrated in real-world applications, \emph{continual learning} is a central question for ensuring long-term adaptability and reliability after deployment. A model may be exposed to a sequence of tasks, domains, and/or data distributions and must learn from new data while retaining previously acquired knowledge. In this setting, one of  central challenges is the stability--plasticity dilemma \citep{grossberg1980does,carpenter1987}. \emph{Plasticity} describes the ability to incorporate new information and  \emph{stability} describes the ability to retain acquired knowledge. As we expose models to longer training horizons and adaptation workflows, excessive plasticity can lead to \emph{catastrophic forgetting} \citep{mccloskey1989,ratcliff1990}, in which learning new information overwrites representations needed for earlier tasks. In contrast, excessive stability restricts the updates required to learn new information.

A substantial body of CL research addresses this dilemma through mechanisms that constrain parameter changes, preserve past data, or allocate additional model capacity. Stability-oriented approaches, such as regularization-based methods \citep{kirkpatrick2017overcoming,nguyen2017variational}, explicitly restrict changes to parameters considered important for previous tasks. Other approaches preserve information from previous tasks through replay or architectural expansion.

At the same time, recent work has increasingly emphasized that CL can also fail because networks lose their ability to adapt. In particular, extended training can produce dormant or saturated units that reduce the effective capacity available for learning new information \citep{sokar2023dormant,lyle2024disentangling}. AF based approaches offer a promising mechanism for maintaining plasticity directly at the level of individual neurons.

This perspective, however, reveals an important limitation in how AFs are currently considered in CL.  An AF may preserve a network's ability to adapt to new data while simultaneously allowing representations to change in ways that accelerate forgetting. 

Nonetheless, AFs could be well suited for studying the relationship between stability and plasticity because they directly control how neurons transform information, influencing gradient propagation, saturation, output distributions, and sensitivity to changing inputs. These properties affect both a network's ability to adapt to new data and its ability to retain previously learned representations. In this work, we examine AFs from a joint stability–plasticity perspective. We classify them into three structural classes to investigate how their defining properties influence CL and to identify which properties promote adaptation, support retention, and guide the design of new AFs.

We identify sparsity, plasticity, and stability as important capabilities for an artificial neural network (ANN) to achieve effective CL. By examining different structural classes of AF, we find that certain properties can provide different benefits: sparsity promotes task distinction, symmetry supports plasticity, and value annealing improves stability. These observations suggest that plasticity and stability need not emerge from the same AF structure, but can instead be supported by combining different structural properties into a single AF.

To verify these findings in combination, we introduce Symmetry-ZeroEncoding-ValueAnnealing (SZA), a novel AF designed to integrate these complementary properties. SZA aims to balance the acquisition of new information with the retention of previously learned knowledge.

We evaluate \textbf{SZA} against standard and CL-oriented AFs on three complementary benchmarks: Continual ImageNet \citep{dohare2024loss}, domain-incremental DN4IL \citep{gowda2023dual}, and class-incremental CIFAR-100\citep{dohare2024loss}. In addition to task performance, we jointly evaluate plasticity and stability, training cost, and preactivation dynamics. Across these benchmarks, the SZA consistently improves stability while maintaining competitive plasticity, achieving relative competitive stability among the AFs evaluated without sacrificing adaptation. These results highlight that AF properties can affect plasticity and stability differently: mechanisms that facilitate adaptation to new information influence the retention of previously acquired representations. Thus, AF design provides a means of regulating the stability–plasticity trade-off through its effects on adaptation and retention.

Our main findings are as follows:

\begin{itemize}

\item We identify three structural classes of AFs and systematically investigate their influence on CL: sparsity reduces task interference and can be induced through zero encoding; symmetry promotes plasticity through balanced gradients; and value annealing at the outer tails enhances stability by assigning smaller gradients to prototypical samples.

\item To verify these properties in combination, we introduce SZA, a novel AF that integrates all three structural properties to jointly promote stability and plasticity. SZA achieves competitive performance across all evaluation metrics and environments.

\item Finally, we provide a mechanistic analysis of how AF structure influences CL through preactivation drift, offering insights into the underlying dynamics of the ANN.

\end{itemize}
Our primary objective is to raise awareness of AF design principles for Continual Learning, rather than to focus on optimizing or benchmarking performance metrics.
\section{ Related Work}

\subsection{Continual Learning Scenarios}

CL  comprises settings that differ in data arrival, task identity availability, and label-space relations \citep{wang2024comprehensive,van2022three}. In \emph{instance-incremental learning}, a single task is presented in sequential batches without distribution shift. \emph{Domain-incremental learning} \citep{hsu2018re} introduces changing input distributions while keeping labels fixed. \emph{Task-incremental}  and \emph{class-incremental learning}\citep{dohare2024loss,van2022three} involve disjoint label spaces, differing only in whether task identity is available at test time.

Additional variants relax these assumptions. \emph{Task-free} and \emph{online} CL \citep{aljundi2019task,aljundi2019gradient} remove explicit task boundaries and restrict training to a single pass over the data. \emph{Blurred-boundary} CL \citep{buzzega2020dark} allows overlapping label spaces, while \emph{continual pre-training} \citep{sun2020ernie} emphasizes transferable representations rather than per-task performance. We adopt the unified framework of \citet{van2022three}, which characterizes scenarios by task structure, granularity, label-space relations, and task-identity availability, to position our task-, domain-, and class-incremental benchmarks.

\subsection{Maintaining Stability and Plasticity}

The stability-plasticity dilemma originated in adaptive resonance theory \citep{grossberg1980does,carpenter1987} and was later linked to catastrophic forgetting in neural networks \citep{mccloskey1989,ratcliff1990}. Many methods prioritize \emph{stability}: replay methods \citep{shin2017continual}, dynamic architectures \citep{yoon2017lifelong}, regularization approaches such as Elastic Weight Consolidation \citep{kirkpatrick2017overcoming}, subspace methods \citep{deng2021flattening}, and Bayesian techniques \citep{nguyen2017variational} all aim to preserve prior knowledge.

More recent work addresses \emph{plasticity loss}, which can arise through dormant neurons \citep{sokar2023dormant} or unit linearization \citep{lyle2024disentangling}, even without severe forgetting. Proposed remedies include weight resets \citep{dohare2024loss}, architectural expansion \citep{liu2025neuroplasticexpansiondeepreinforcement}, and interventions that directly modify training dynamics, such as adaptive activations \citep{delfosse2021adaptive}. However, most approaches focus on either stability or plasticity in isolation and rely on mechanisms external to the network's core dynamics.

\subsection{Activation Functions}
AFs have evolved from step functions \citep{mcculloch1943logical} to sigmoid and tanh activations \citep{rumelhart1986learning}, and later to ReLU \citep{nair2010rectified}, whose success in deep learning was popularized by AlexNet \citep{krizhevsky2012imagenet}. Numerous variants like Leaky ReLU \citep{maas2013rectifier}, PReLU \citep{he2015delving}, ELU \citep{clevert2015fast}, GELU \citep{hendrycks2016gaussianerrorlinearunits}, SELU \citep{klambauer2017self}, and Swish \citep{ramachandran2017searching} which address issues such as vanishing gradients and dead neurons.

Trainable AFs, such as PAU \citep{molina2019pad}, adapt their shape during learning but often incur additional computational cost. More recently, AFs designed specifically for CL have emerged. ReLUDown \citep{kunzel2025simple} preserves gradient flow while limiting representational drift for plasticity, whereas Elephant \citep{lan2023elephant} encourages sparse gradients for stability.
\begin{figure*}[!b]
    \centering
    \includegraphics[width=1.\linewidth]{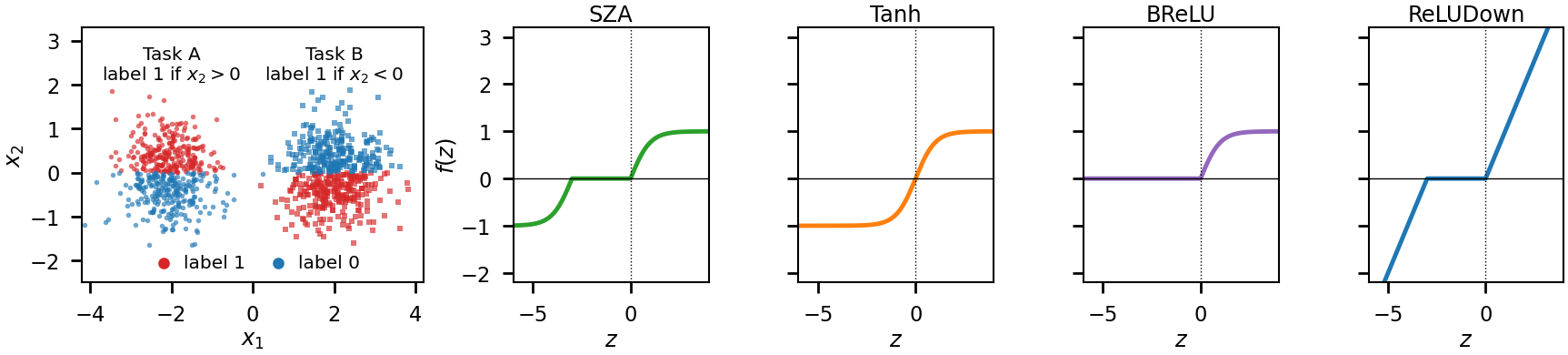}
    \caption{\textbf{Toy problem used to illustrate the design principles.}
    Two tasks occupy different regions of a 2D input space and require
    conflicting labels. Display of the three AFs SZA(Symmetry, Zero Encoding, Value Annealing), Tanh(Symmetry, Value Annealing), BReLU(Zero Encoding, Value Annealing), ReLUDown((Symmetry, Zero Encoding))}
    \label{fig:toy}
\end{figure*}

\section{Design Principles for Activation Functions}
\label{sec:requirements}

AFs are typically only viewed as sources of nonlinearity, evaluated through predictive performance or used to detect distribution shifts and out-of-distribution inputs. However, these perspectives overlook their role in shaping internal dynamics during training. By determining which signals propagate, AFs influence how representations evolve and the ANN’s efficiency, robustness, and adaptability.

This role becomes particularly important in CL, where an ANN must continuously adapt its representations to new data while retaining knowledge acquired from previous tasks. In this setting, the properties of an AF directly influence how gradients propagate during learning, but also which representations are activated and how much they change when new data are encountered. Consequently, the shape of the AF influences the balance between adaptation to new information and preservation of existing knowledge. 

We identify three desirable capabilities that are relevant in this setting: \emph{sparsity}, \emph{plasticity}, and \emph{stability}. Sparsity determines which units participate in representing a given input and thereby influences the overlap between representations, affecting how strongly learning on new data interferes with previously acquired knowledge. Plasticity concerns whether the network remains capable of modifying its representations as new data is encountered. Stability concerns the preservation of previously established representations and parameters in the presence of subsequent learning. These capabilities are not independent of the AF: the shape of the AF and its derivative directly determine the conditions under which each property can emerge, as well as how they interact with one another during training.

In this section, we formulate three core design principles for AF design to facilitate these capabilities. For each principle, we identify the underlying target property and isolate the structural mechanism that realizes it. We then unite these principles to construct our proposed AF, \textbf{\textsc{SZA}}. Rather than just optimizing an AF, our aim is to identify structural properties of AFs that support desirable network dynamics.

We illustrate each principle on a toy problem (Fig.~\ref{fig:toy}) in which two tasks occupy different input regions but follow conflicting labeling rules. We compare four AFs, each satisfying a different subset of our three properties. \textbf{Tanh} is point-symmetric and anneals values through its saturating tails, but has no hard zero region. \textbf{BReLU} maps all negative inputs exactly to zero and anneals values on the positive side exactly like Tanh, but is not symmetric. \textbf{ReLUDown} has a hard zero region on $[-3, 0)$ and is point-symmetric, but its outer branches are linear and therefore provide no value annealing. \textbf{SZA}, our proposed AF, combines all three principles. Consequently, each principle is satisfied by exactly three of the four AFs and violated by one, allowing us to compare their effects across AFs.

\subsection{Sparsity via Hard Zero Encoding}
Sparse representations in CL are desirable because they reduce interference between representations learned at different stages.  When inputs are sparse, different inputs activate partially distinct subsets of the network. This reduces overlap between their representations and the parameter updates of following tasks. Sparse representations naturally partition the network and thus keep active processing routes plastic for new inputs while stabilizing routes unused by the current update \cite{lassig2023bio}. Recent CL approaches explicitly exploit sparse activity to reduce interference between learned representations \cite{yan2022learning}.

The existing approaches often achieve sparsity through external mechanisms like sparsification objectives or architectural constraints. This raises the question whether sparsity can be achieved internally with the right AF. 

Importantly, the goal is not maximal sparsity. Sparsity reduces interference when different inputs engage sufficiently distinct subsets of units, whereas excessive suppression can discard information and limit adaptive capacity.  The relevant objective is therefore \emph{controlled sparsity}: suppress enough units to reduce representational and parameter-update overlap, while retaining enough active units to preserve relevant information and support learning. 

These considerations motivate \emph{Real zero encoding} region, in which the AF contains a non-empty region of pre-activation values that is mapped exactly to zero,$    f(z)=0 \qquad \text{for } z\in\mathcal{Z}_0,$
where $\mathcal{Z}_0$ denotes the zero region. Unlike activations that produce small non-zero outputs, a real zero region explicitly suppresses sub-threshold signals and therefore provides a direct mechanism for controlling which units participate in a representation. Rectifying nonlinearities provide a well-established example of how such zeros can produce sparse representations \cite{glorot2011deep}.

The width and location of the zero region determine how frequently units are suppressed and which part of the pre-activation distribution is filtered. The Real zero encoding thus enables the AF to induce selective representations through a simple structural mechanism. By controlling unit participation at this level, we encourage reduced co-activation and parameter-update overlap without requiring separate sparsification mechanisms. In this way, sparsity becomes an intrinsic property of the AF that can contribute to the CL objective of maintaining plasticity for new information while preserving stability in previously established representations.

\begin{figure}[h!]
    \centering
    \includegraphics[width=1.0\linewidth]{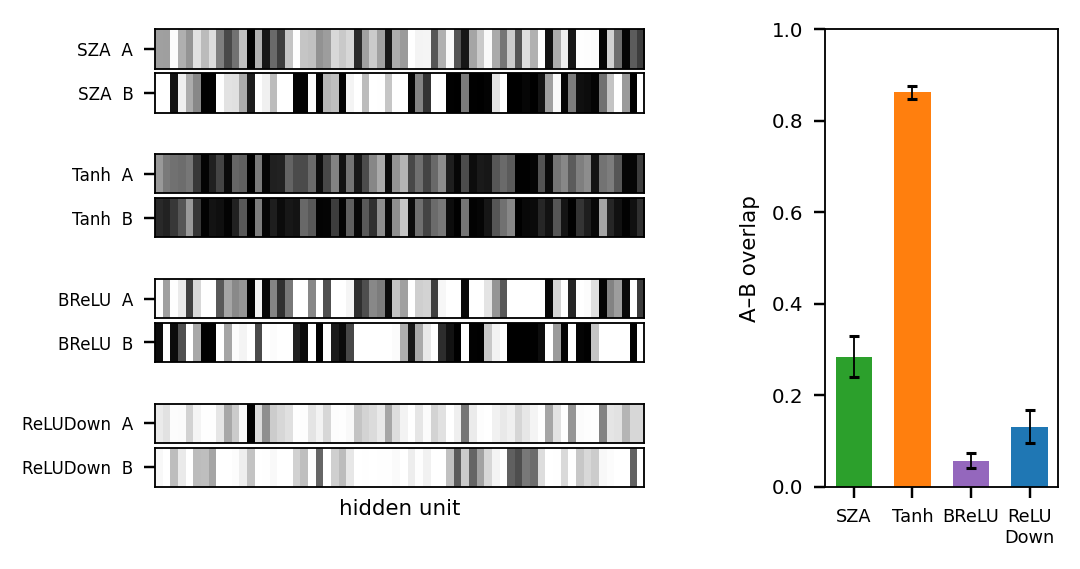}
    \caption{\textbf{Hard zeros give task-specific pathways} (Left)~Mean activity of the first hidden layer's units on each task\\ 
    (Right)~Task Overlap of Task A and B}
    \label{fig:sparsity}
\end{figure}

Figure~\ref{fig:sparsity} illustrates this effect in the toy problem. After training on both tasks, AFs with an encoding that includes an exact zero encoding (SZA, BReLU, ReLUDown) exhibit less task overlap than Tanh, whose encoding lacks such a region.

\subsection{Plasticity via Point Symmetry}
For a network to maintain plasticity throughout training, its pre-activation distributions should remain in regimes where the AF provides meaningful gradients. These distributions should remain stable over time, ensuring that each task has access to a consistent level of representational capacity. Tracking how these pre-activation distributions shift over time shows whether a network preserves enough active capacity for future tasks.

A network can maintain task performance even as an increasing fraction of its neurons become inactive or operate predominantly within a single linear regime of the AF. Such changes can restrict future adaptation without immediately affecting performance, particularly in overparameterized networks. Tracking pre-activation distributions thus provides a more direct measure of the internal conditions for CL.

$
\frac{\partial L}{\partial a}f'(z).
$
Even when upstream gradients are approximately balanced, an asymmetric derivative (f'(z)) can give neurons in different regions of the AF unequal access to gradient updates. Neurons in regions with small derivatives receive weaker updates, while those in regions with larger derivatives remain more responsive to learning. Repeated over training, this imbalance contributes to systematic drift in pre-activation distributions.

The consequences depend on the AF. For ReLU, a shift toward negative pre-activations increases the fraction of inactive neurons, which produce zero outputs and receive zero local gradients. If this inactivity persists across the input distribution, these neurons can become effectively dormant. LeakyReLU avoids exact inactivity through its nonzero negative-side derivative, but a distribution concentrated on either branch may still leave neurons operating predominantly in a linear regime. More generally, the effect of distributional drift depends on the derivative structure of the AF.

This motivates considering AFs whose derivatives do not introduce directional asymmetry. In particular, we focus on AFs with $180^\circ$ rotational point symmetry about $z=c$, whose derivative satisfies
$
f'(c+x)=f'(c-x).
$
Thus, the AF provides equal derivative magnitudes at symmetric locations around (c). Although this property does not guarantee balanced gradients, since upstream gradients may themselves be asymmetric, it removes one potential source of asymmetry introduced by the structure of the AF.

Under common zero-mean initialization schemes, sufficiently wide networks often begin with pre-activations centered near zero. This motivates placing the AF's nonlinear transition region near the origin, while allowing its symmetry center to shift when required by the desired activation shape. 

\begin{figure}[h!]
    \centering
    \includegraphics[width=1.0\linewidth]{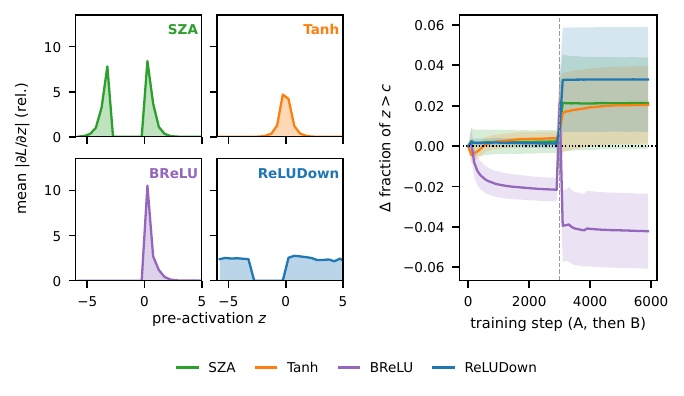}
    \caption{\textbf{Asymmetric derivatives lead to Preactivation Shifts} (Left)Mean gradient magnitude received by units as a function of their pre-activation (Right)~Change in the Preactivations, during training on A and then B (dashed: task switch)}
    \label{fig:plasticity}
\end{figure}

Figure~\ref{fig:plasticity} illustrates this mechanism in a toy problem. For BReLU, gradients are nonzero only for samples in the positive activation regime. In contrast, Tanh, which is point-symmetric about the origin, distributes gradient magnitudes more symmetrically around zero. Similar behavior is observed for SZA and ReLUDown, whose symmetry points are located at -1.5.

Interestingly, during training on a single task, SZA, Tanh, and ReLUDown exhibit only minor shifts in their preactivation distributions, whereas BReLU undergoes a more pronounced shift in the standard learning process of Task A. Following the task transition, all AFs exhibit substantial preactivation shifts, with BReLU showing the largest change.

\subsection{Stability via Value Annealing}
We begin by considering stability from the perspective of gradient transmission through the AF. Let $h=f(z)$ denote the activation of a neuron. During backpropagation, the gradient with respect to its preactivation is given by
$\frac{\partial \mathcal{L}}{\partial z}
=
\frac{\partial \mathcal{L}}{\partial h} f'(z).
$Thus, while the activation derivative $f'(z)$ does not by itself determine the magnitude of a parameter update, it regulates the gradient propagated through the neuron. Small activation derivatives therefore reduce the local sensitivity of the corresponding representation to subsequent parameter updates. From a CL perspective, this provides a natural mechanism through which parts of a learned representation can become more stable while others remain plastic.

AFs like ReLU and LeakyReLU provide only a binary form of such gradient modulation. Consequently, conditional on a neuron being active, the activation derivative does not have the ability to distinguish between samples with different degrees of representativeness: all active samples transmit the upstream gradient without attenuation from the activation itself. Differences in their parameter updates can still arise from the upstream loss gradient and the input-dependent Jacobian, but ReLU does not provide such a mechanism for regulating these updates based on their importance. Smooth saturating activations such as Tanh provide a different mechanism. Its derivative decreases continuously as $|z|$ increases and approaches zero in the saturated regimes. This creates a continuous relationship between a neuron's operating point and the amount of gradient transmitted through it.  We found that this value annealing(we specifically mean the structure of the AF with a decreasing gradient into the outer tails, not be mistaken for temporal annealing schemes) property of AFs leads to an implicit decision-boundary-distance-dependent regulation for samples.

\begin{figure}[h!]
    \centering
    \includegraphics[width=1.0\linewidth]{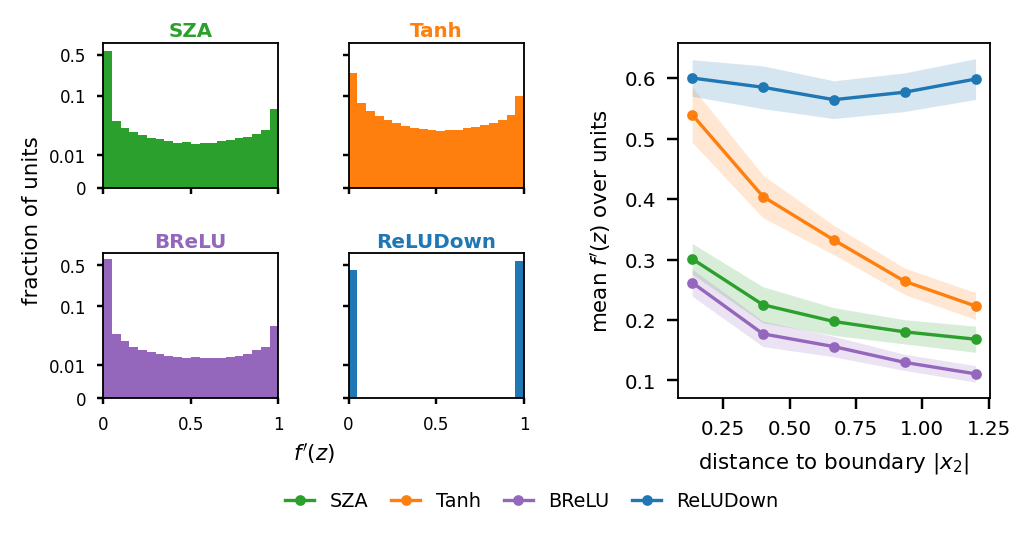}
    \caption{\textbf{Value Annealing provides distance dependent gradient modulation.} (Left) Gradient recieved by each neuron (Right) Gradient dependent on the distance of the sample to the decision boundary}
    \label{annealing}
\end{figure}

The toy problem and our experiments (Fig.~\ref{annealing}) illustrate how SZA, BReLU, and Tanh's continuously varying derivatives regulate sample-wise sensitivity according to classification margin. Unlike ReLUDown, whose unit-sample derivatives take only two values (0 and 1), the value annealing AFs provide a continuum of gradient magnitudes. In the toy setting, samples farther from the decision boundary exhibit smaller derivatives, while the active-unit fractions of ReLUDown show no comparable dependence. We observe a similar trend in our experiments: prototypical samples tend to exhibit smaller derivatives, whereas samples with smaller classification margins exhibit larger derivatives. This suggests that Value Annealing implicitly reduces the sensitivity of well-established representations to further updates while preserving greater capacity for adaptation in less confidently classified regions closer to the decision boundary.

\subsection{Combining the Design Principles}

We combine the three design principles into a single AF, 
\textbf{SZA}, as one possible realization of the proposed design framework 
(Fig.~\ref{fig:toy}). Our objective is to verify whether hard-zero encoding, 
point symmetry, and continuous gradient attenuation can be incorporated into 
a common AF and jointly support desirable dynamics in 
continual learning. For a saturation bound $\alpha > 0$ and a zero-region 
endpoint $d < 0$, we define SZA as
\begin{equation}
\mathrm{SZA}(x) =
\begin{cases}
\alpha \tanh(x), & x \geq 0,\\
0, & d \leq x < 0,\\
\alpha \tanh(x-d), & x < d.
\end{cases}
\end{equation}

Each component of this construction corresponds to one of the proposed 
design principles:

\textbf{Hard-zero encoding (sparsity).}
    The interval $[d,0]$ is mapped exactly to zero, suppressing unit activity 
    for pre-activations within this region. This provides an intrinsic 
    mechanism for inducing sparse representations without an explicit 
    sparsification objective.
    
 \textbf{Value Annealing (stability).}
    Outside the zero region, the function follows shifted and scaled 
    $\tanh$ branches. Their derivatives decrease toward zero as 
    pre-activations move farther into the corresponding tails. This provides 
    operating-point-dependent modulation of local gradient transmission, 
    which may reduce the sensitivity of established representations to 
    subsequent updates.
    
\textbf{Point symmetry (plasticity).}
    SZA is point-symmetric about $(d/2,0)$, giving mirrored pre-activation 
    values and equal derivative magnitudes wherever the derivative is 
    defined. This removes one potential source of directional imbalance 
    arising from the activation derivative. The symmetry center is shifted 
    from the origin to ensure better initialization statistics. The 
    resulting effect on sustained plasticity remains an empirical question.

 To further examine the contribution of symmetry, we also consider Bounded ReLU 
(BReLU), an ablation that retains the positive branch and the hard-zero 
negative regime but removes the negative saturating branch.

\begin{table*}[b!]
\caption{Plasticity and stability across all three benchmarks (mean $\pm$ std).}
\label{tab:sza}
\centering
\footnotesize
\setlength{\tabcolsep}{3pt}
\renewcommand{\arraystretch}{0.9}

\begin{tabular*}{\textwidth}{@{\extracolsep{\fill}}lccc|cccc||ccc}
\hline
& & & & \multicolumn{4}{c|}{Plasticity}
& \multicolumn{3}{c}{Stability} \\
\cline{5-8}
\cline{9-11}
Function & S & Z & A
& Cont. ImageNet & Rel. Plast.
& DN4IL & CIFAR-100
& Cont. ImageNet & Rel. Stab. & DN4IL \\
\hline
LeakyReLU & & & &
0.858$\pm$0.003 & 100.8\% & 0.403$\pm$0.049 & 0.707$\pm$0.006 &0.754$\pm$0.004 & 88.8\% & 0.157$\pm$0.022 \\

RRelu & & & &
0.867$\pm$0.005 &101.1\% & 0.376$\pm$0.082 & 0.685$\pm$0.008 &0.742$\pm$0.005 & 85.6\% & 0.132$\pm$0.041 \\

PAU & & & &
0.830$\pm$0.004 &95.7\% & 0.405$\pm$0.051 & 0.699$\pm$0.009 &0.755$\pm$0.005 & 90.1\% & 0.133$\pm$0.023 \\

\midrule
Linear & S & & &
0.861$\pm$0.004 & 103.6\%& 0.079$\pm$0.018 & 0.235$\pm$0.006 &0.756$\pm$0.004 & 87.8\% & 0.021$\pm$0.021 \\
ReLU & & Z & &
0.709$\pm$0.003 & 76.6\% & 0.412$\pm$0.054 & 0.700$\pm$0.005 &0.648$\pm$0.006 & 91.3\% & 0.158$\pm$0.027 \\

SELU & & & A &
0.844$\pm$0.003 & 93.2\% & 0.381$\pm$0.069 & 0.641$\pm$0.006 &0.781$\pm$0.005 & 92.5\% & 0.130$\pm$0.038 \\

\midrule
ReLUDown & S & Z & &
\textbf{0.882$\pm$0.003} & 101.3\% & 0.416$\pm$0.053 & 0.703$\pm$0.002 &0.797$\pm$0.004 & 90.4\% & 0.153$\pm$0.028 \\
Tanh & S & & A &
0.749$\pm$0.002 & 103.1\% & 0.263$\pm$0.026 & 0.369$\pm$0.006 &0.714$\pm$0.004 & 95.3\% & 0.085$\pm$0.015 \\
BReLU & & Z & A &
0.615$\pm$0.003 &62.5\% & 0.370$\pm$0.031 & 0.696$\pm$0.010 &0.580$\pm$0.005 & 94.3\% & 0.149$\pm$0.012 \\
\midrule
\textbf{SZA} & S & Z & A &
0.867$\pm$0.003 & \textbf{107.1\%} & \textbf{0.425$\pm$0.054} & \textbf{0.710$\pm$0.004} &\textbf{0.838$\pm$0.004} & \textbf{96.7\%} & \textbf{0.160$\pm$0.031} \\
\bottomrule
\end{tabular*}
\end{table*}
\section{Experimental Analysis}
\label{sec:experiments}

To evaluate different AFs and examine the theoretical motivations introduced in the toy problem, we organize our experiments around three research questions.

\noindent\textbf{(Q1) Do symmetry, zero encoding, and value annealing retain their intended benefits in more complex CL settings?}
We investigate the individual contributions of these three properties to CL performance. Specifically, we examine their effects on \textbf{plasticity (Q1.1)}, measuring the ability to adapt to new tasks; \textbf{stability (Q1.2)}, assessing the retention of previously acquired knowledge; and \textbf{sparsity (Q1.3)}, analyzing how activation patterns influence the effective representational capacity of the network. These experiments establish whether the behaviors observed in the toy problem generalize to more challenging benchmarks.

\noindent\textbf{(Q2) Can symmetry, zero encoding, and value annealing be combined without compromising their individual benefits?}
We investigate the interactions between the three properties by comparing single-property, dual-property, and full-combination variants. This analysis examines whether integrating all three mechanisms into SZA alleviates the trade-offs observed in individual variants and whether removing any property compromises adaptation or knowledge retention.

\noindent\textbf{(Q3) How do preactivation distributions and sparsity dynamics explain the observed CL behavior?}
We analyze the internal representations of the network to connect activation-level dynamics with benchmark performance. By tracking preactivation distributions and layer-wise sparsity throughout training, we investigate how the different AFs influence representational drift, gradient availability, and neuronal dormancy. This analysis provides a mechanistic perspective on the plasticity--stability trade-off and the role of controlled sparsity in CL.

\subsection{Datasets and Metrics}
We evaluate our method on three complementary CL benchmarks. \textbf{Continual ImageNet} \citep{dohare2024loss} consists of a long sequence of binary classification tasks formed from randomly sampled ImageNet class pairs, challenging the model to balance plasticity and stability over thousands of task transitions. \textbf{DN4IL} \citep{gowda2023dual} comprises six domains from DomainNet \citep{peng2019moment} and evaluates domain-incremental learning with a fixed label space. \textbf{Incremental CIFAR-100} \citep{dohare2024loss} evaluates class-incremental learning, in which new classes are introduced sequentially\footnote{\textit{Code will be released upon acceptance.}}.

\textbf{Plasticity} is measured as the mean accuracy on each new task immediately after learning it, while \textbf{Stability} measures accuracy on previously learned tasks under the current model parameters.

For Continual ImageNet, we additionally report \textbf{relative plasticity}, defined as the final performance divided by the initial performance, and \textbf{relative stability}, defined as stability divided by plasticity. We focus on Continual ImageNet for these relative metrics because its long training horizon provides a suitable setting for examining the long-term effects of CL. These relative metrics do not help us to quantify the performance but rather give us more insight into the behavior of the AF . For example, a network exhibiting high relative plasticity but low absolute plasticity demonstrates an ability to preserve its encoding capacity following longer training horizions, suggesting the presence of underlying mechanisms that support this capacity.

We also analyze \textbf{preactivation distributions} and \textbf{sparsity} to diagnose representational drift and activation saturation. Preactivations are espacially important to understand plasticity on a deeper level than just performance. Stable preactivations around a nonlinear operating regime indicate that a network can continue processing samples in a manner consistent with its initial training dynamics. Furthermore, this analysis can reveal networks that have lost plasticity despite maintaining apparently stable performance, as their task may still be solved through suboptimal network dynamics, such as linearized or dormant regimes. Identifying these networks is important, as their performance alone may conceal an underlying loss of plasticity, which will appear at more complex problems.

We decide to use a wide variety of AFs as baselines. We do not use non AF approaches to CL as baselines, due to our objective being to evaluate AF’s structure and gain a deeper understanding of the training behavior.

Hyperparameters and training configurations are provided in Appendix~\ref{appendix}. In the results table, AFs are grouped according to their properties, with lower rows progressively incorporating a broader combination of symmetry, zero encoding, and value annealing. The following AFs (ReLUDown, BReLU, and Tanh) serve as component ablations, allowing us to isolate the contributions of individual design choices in our proposed SZA.

\subsection{Results and Discussion}
\label{sec:empirical_evaluation}

\noindent\textbf{(Q1) Do symmetry, zero encoding, and value
annealing retain their intended benefits in complex continual
learning settings?}

\noindent\textbf{(Q1.1) Symmetry and plasticity:}
Symmetry is intended to support plasticity by reducing
directional bias in activation responses, potentially allowing
the network to adapt more effectively as the input
distribution changes across tasks. The results in
Table~\ref{tab:sza} show that the symmetric \textsc{Linear}
activation achieves $103.6\%$ relative plasticity on
Continual ImageNet. However, its absolute plasticity on DN4IL
($0.079$) and CIFAR-100 ($0.235$) is substantially lower.
This limitation highlights that symmetry alone is insufficient
to ensure strong adaptation across diverse continual learning
settings. In particular, the absence of nonlinearity in
\textsc{Linear} limits its representational flexibility.

These results suggest that symmetry can support adaptation,
but its effectiveness also depends on the AF's
capacity to represent complex input distributions. The role
of symmetry must therefore be considered alongside the other
mechanisms that influence gradient behavior.

\noindent\textbf{(Q1.2) Value annealing and stability:}
Value annealing is designed to promote stability by regulating
activation values during training, with the aim of limiting
disruptive changes to representations associated with
previously learned tasks. The \textsc{SELU} activation,
which incorporates value annealing without the other two
properties, provides an initial assessment of this mechanism.
It achieves a stability of $0.781$ and relative
stability of $92.5\%$ on Continual ImageNet.

These results indicate that value annealing can be associated
with strong knowledge retention even when used in isolation.
However, its effect must be evaluated alongside plasticity:
preserving existing representations is beneficial only if
the network retains sufficient capacity to learn new tasks.
The subsequent ablation analysis investigates whether
combining value annealing with symmetry and zero encoding
can improve this balance.

\noindent\textbf{(Q1.3) Zero encoding and sparsity:}
Zero encoding introduces an explicit zero-valued response,
allowing inactive neurons to contribute nothing to a layer's
output. This mechanism enables sparse representations, which
can reduce interference between tasks by limiting the number
of simultaneously active neurons. However, its effectiveness
depends on maintaining a balance between active and inactive
units. If neurons progressively become dormant, the 
effective capacity of the network to learn new tasks decreases.

\begin{figure}[h]
    \centering
    \includegraphics[width=1\linewidth]{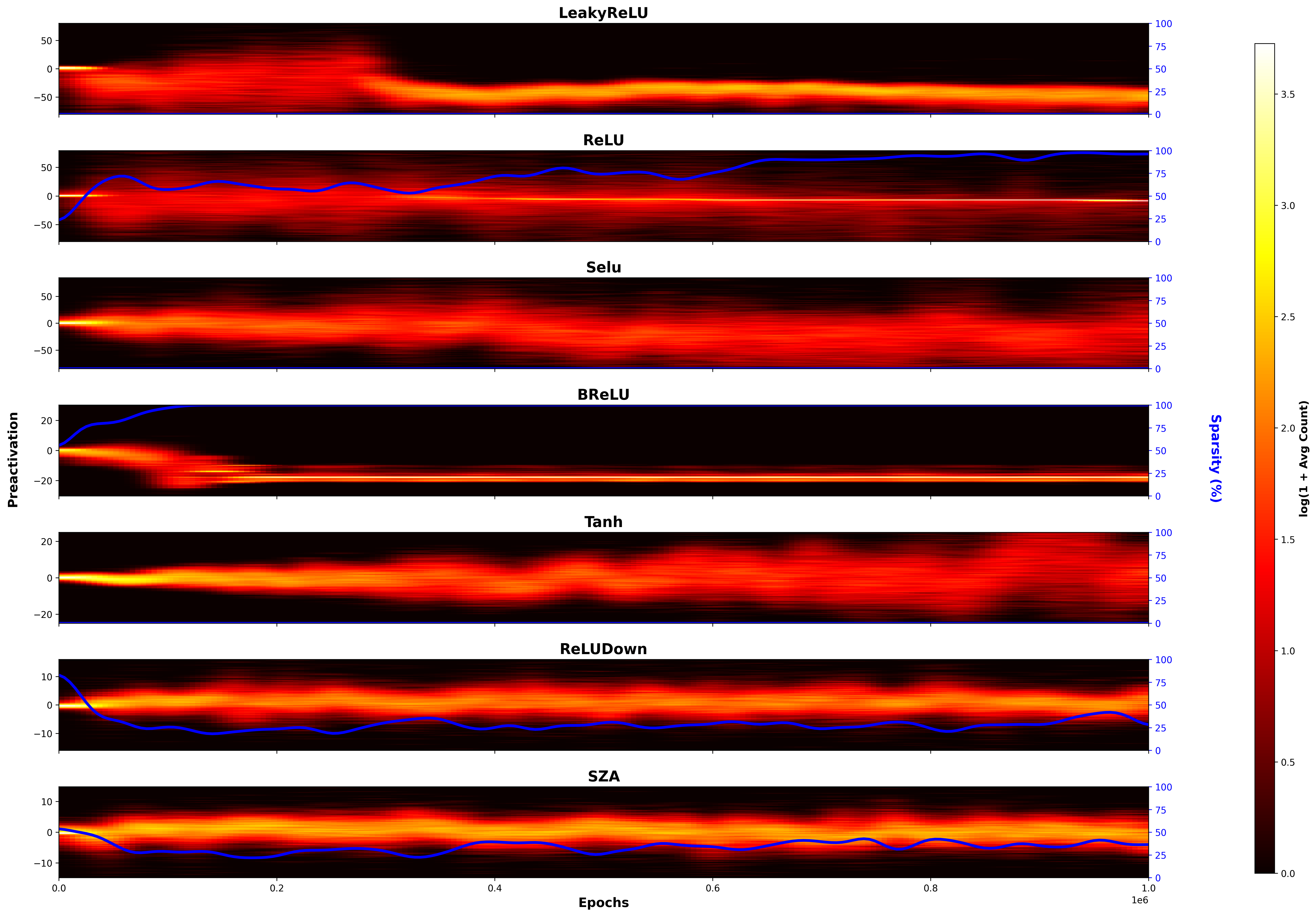}
    \caption{\textbf{Evolution of the preactivation distribution(red-yellow) and sparsity(blue) over 1e6 Epochs} for  Leaky ReLU, ReLU, BReLU, Tanh, ReLUDown, and SZA.}
    \label{preactevaluatuon}
\end{figure}

The representation-level analysis in
Figure~\ref{preactevaluatuon} illustrates this distinction.
Both \textsc{ReLU} and \textsc{BReLU} produce sparse
representations through zero encoding, but their activation
dynamics can lead to a progressive accumulation of dormant
neurons, potentially restricting plasticity. This highlights
that unregulated sparsity alone is not sufficient.

By comparison, \textsc{LeakyReLU}, \textsc{Tanh}, and
\textsc{SELU} do not introduce exact zero-valued responses
through their AFs in the same way. They
therefore provide useful contrasts for examining the role
of explicit zero encoding in producing sparse representations.
Overall, these observations motivate the need to combine
zero encoding with mechanisms that preserve adaptation
capacity and prevent excessive neuronal dormancy.

\noindent\textbf{(Q2) Can the three properties be combined
without compromising their individual benefits?}

The ablation results in Table~\ref{tab:sza} reveal how the
three properties interact when incorporated into the same
AF. Each dual-property(ReLUDown, Tanh, BReLU) variant exhibits
distinct strengths and limitations, providing insight into
whether the properties complement one another showcased in \textbf{(Q1)}.

The full SZA configuration combines all three properties
and achieves a more balanced performance profile. It attains
the highest relative plasticity ($107.1\%$), the highest
plasticity on DN4IL ($0.425$) and CIFAR-100 ($0.710$), and
the highest absolute and relative stability on Continual
ImageNet ($0.838$ and $96.7\%$, respectively). Although its
absolute Continual ImageNet plasticity ($0.867$) is slightly
below that of \textsc{ReLUDown}, SZA improves stability while
maintaining strong adaptation across the other benchmarks.

Symmetry supports adaptation, value annealing
promotes retention, and zero encoding enables sparse
representations. In combination as SZA provides a more
balanced trade-off between plasticity and stability than
the individual- and dual-property variants, supporting the
design rationale behind the proposed AF.

\noindent\textbf{(Q3) How do preactivation distributions explain the observed behavior?}

Figure~\ref{preactevaluatuon} provides insight into the activation dynamics underlying the performance differences in Table~\ref{tab:sza}. The evolving preactivation distributions of \textsc{LeakyReLU}, \textsc{ReLU}, and \textsc{BReLU} reveal distributional shifts that can alter gradient propagation and limit adaptation. In contrast, symmetric activations, including \textsc{Tanh}, \textsc{ReLUDown}, and SZA, exhibit different distributional dynamics, consistent with symmetry reducing directional bias during learning. However, the results for \textsc{Tanh} show that symmetry alone does not guarantee strong absolute performance.

These distributions also provide insight into knowledge retention. Substantial shifts in preactivation values can change neuron operating regions and affect the preservation of previously learned representations. Value annealing aims to regulate these changes while maintaining the capacity to learn new tasks. This interpretation is consistent with SZA achieving $0.838$ absolute and $96.7\%$ relative stability on Continual ImageNet, compared with $0.797$ and $90.4\%$, respectively, for \textsc{ReLUDown}. Overall, the observed activation dynamics support the complementary roles of symmetry in promoting adaptation and value annealing in improving knowledge retention.

\section{Discussion}
 
In this work, we showcase how specific structural properties of AFs effect ANN behavior in continual learning. We systematically isolated and analyzed three core design properties, point symmetry, hard-zero encoding, and value annealing, showing how each property shapes gradient balance, reduce task overlap and minimizes task interference. To validate these theoretical insights in combination, we introduced (SZA), a novel AF that harmonizes all three structural mechanisms into a single unified formulation. Through  empirical evaluations across task-, domain-, and class-incremental benchmarks, \textbf{we demonstrated that SZA achieves competitive knowledge retention and competitive adaptation speed}.
The empirical success of SZA underscores the vital role that its individual structural mechanisms play in regulating core continual learning dynamics. 

\textbf{Point symmetry directly promotes plasticity} by ensuring balanced derivative magnitudes around the transition center, which eliminates  directional bias during backpropagation and prevents  preactivation drift and neuronal dormancy.

\textbf{Hard-zero encoding directly induces intrinsic sparsity} by mapping a precise preactivation interval strictly to zero; by filtering sub-threshold signals, this mechanism minimizes co-activation overlap and reduces parameter-update interference between sequentially encountered tasks. 

\textbf{Value annealing directly enhances stability} through smoothly saturating outer branches that provide margin-dependent gradient modulation, dampening updates for well-established prototypical representations while preserving gradient sensitivity for less confident samples near decision boundaries.

Looking forward, future work should investigate activation-dependent interventions jointly with modern optimizers, normalization layers, and deep architectures, such as transformers, to decouple activation-specific dynamics from broader architectural choices. Future work should also scale these principled activation designs to complex real-world environments, including continual pre-training of LLMs and sequential decision-making frameworks. 
It is important to emphasize that these principles should serve as a foundation understanding the underlying causes of CL problems. By addressing these issues at a fundamental network level, they can complement and be combined with more complex approaches, such as regularization or replay-based methods, to further improve network performance.

\newpage
{
    \small
    \bibliographystyle{ieeenat_fullname}
    \bibliography{main}
}
\appendix
\section{AI Usage Statement}
AI tools were used solely to improve the clarity and readability of the manuscript and to assist in the visualization and design of figures. No AI tools were used to conduct experiments, generate experimental results, or perform scientific analyses. All experimental procedures and results were produced by the authors.
\newpage
\label{appendix}
\section{Reproducibility Statement}
To facilitate reproducibility, we provide detailed descriptions of the proposed method, model architecture, training procedure, and experimental setup. We report the datasets, preprocessing steps, hyperparameters, and evaluation protocols used in our experiments to enable independent verification of our results. 

The implementation code will be made publicly available on GitHub in the future to support reproducibility and further research.

\section{Hyperparameters and Environments}
\subsection{Toy Problem}
\label{app:toy}

\paragraph{Data and protocol.}
Both tasks are binary classification problems on $\mathbb{R}^2$ with $N{=}500$ samples each.
Inputs are drawn from Gaussians with standard deviation $0.6$, centred at $(-2,0)$ for task~A and $(+2,0)$ for task~B.
The label is $\mathbb{1}[x_2>0]$ for A and $\mathbb{1}[x_2<0]$ for B, so the two rules conflict.
The data are drawn once and kept fixed, random seeds only change the network initialisation.
The network is trained on A for 3000 steps and then on B for 3000 steps, without replay, regularisation, or any reset of the optimiser state.
Accuracies are measured on the training samples of each task, since we study retention and not generalisation.

\paragraph{Model and optimisation.}
We use a fully connected network $2\!\to\!64\!\to\!64\!\to\!1$ with the activation under study after both hidden layers and a single logit output, trained with the binary cross-entropy loss.
Weights are initialised as $W_1\sim\mathcal{N}(0,1)$, $W_2\sim\mathcal{N}(0,(1.5/\sqrt{64})^2)$, $W_3\sim\mathcal{N}(0,0.3^2)$.
Biases are initialised to $0$, except in the plasticity experiment (Fig.~\ref{fig:plasticity}).
We use full-batch Adam with learning rate $5\cdot10^{-3}$, $\beta_1{=}0.9$, $\beta_2{=}0.999$, $\epsilon{=}10^{-8}$.
All experiments run on a CPU in a few minutes.

\subsection{Incremental CIFAR-100}
\label{app:cl_cifar}

\paragraph{Data and protocol.}
Class-incremental CIFAR-100 introduces the 100 classes in 20 increments of five classes: the model is first trained on 5 classes, then on 10, and so on until all 100 classes are available.
Each class has 600 images, split into 450 for training, 50 for validation and 100 for testing, and the model is evaluated at every stage on all classes seen so far.
At each increment the model is trained on the full data of all classes available up to that point, for 200 epochs, giving 4000 epochs in total.
The checkpoint with the best validation accuracy is kept and used to initialise the next increment (early stopping per increment).
Images are scaled to $[0,1]$ and standardised per channel; the training set additionally uses random horizontal flips ($p{=}0.5$), random crops after padding by 4 pixels, and random rotations of up to $15^\circ$.

\paragraph{Model and optimisation.}
We use a ResNet-18 with four residual stages, a 512-dimensional final representation and a linear output layer that is expanded by five outputs at every increment.
The model is trained with the cross-entropy loss and SGD with learning rate $0.1$, momentum $0.9$, weight decay $5\cdot10^{-4}$ and batch size $100$.

\subsection{DN4IL}
\label{app:cl_dn4il}

\paragraph{Data and protocol.}
DN4IL is a domain-incremental benchmark, curated from DomainNet, in which the set of object categories stays fixed while the visual domain changes.
It contains 100 categories (20 supercategories with five classes each) in six domains (Clipart, Infograph, Painting, Quickdraw, Real, Sketch), with about 67k training and 19k test images, balanced over classes and domains.
The six domains form six sequential tasks, and after each task the model is evaluated on all domains seen so far.
Images are resized to $64\times64$ and normalised.  

\paragraph{Model and optimisation.}
We use a ResNet-18 with four residual stages, a 512-dimensional final representation and a linear classifier over the 100 categories.
The model is trained with the cross-entropy loss and SGD with learning rate $0.003$, momentum $0.9$, no weight decay and batch size $32$.
\subsection{Continual ImageNet}
\label{app:cl_imgnet}

\paragraph{Data and protocol.}
Continual ImageNet is a sequence of 5000 tasks, each a classification between two image classes randomly chosen from the 1000 ImageNet categories.
Only the classes of the current task are available during training.
The dataset follows the standard ImageNet training, validation and test split; images are resized to $3\times32\times32$ and normalised with the mean and standard deviation of the ImageNet training set.
Each task is trained for 250 epochs, and performance is evaluated after each task on the most recently encountered classes.

\paragraph{Model and optimisation.}
We use a custom CNN with three convolutional layers and two fully connected layers (hidden size 512) and a seperate linear output layer for each task.The model is trained with the cross-entropy loss and SGD with learning rate $0.01$, momentum $0.9$, no weight decay and batch size $100$.

\begin{table*}[b!]
\caption{Plasticity, stability, and relative plasticity,stability across all three benchmarks (mean $\pm$ std).}
\label{tab:combined}
\footnotesize
\begin{center}
\resizebox{\textwidth}{!}{%
\begin{tabular}{lccc|cccc|cc|c}
\toprule
& \multicolumn{3}{c|}{} & \multicolumn{4}{c|}{Continual ImageNet} & \multicolumn{2}{c|}{DN4IL} & \multicolumn{1}{c}{CIFAR-100} \\
\cmidrule(lr){5-8} \cmidrule(lr){9-10} \cmidrule(lr){11-11}
Function & S & Z & A & Plast. & Rel. Plast. & Stab. & Rel. Stab. & Plast. & Stab. & Plast. \\
\hline
Leaky ReLU & & & & 0.858$\pm$0.003 & 100.8\% & 0.754$\pm$0.004 & 87.9\% & 0.403$\pm$0.049 & 0.157$\pm$0.022 & 0.707$\pm$0.006 \\
RRelu      & & & & 0.867$\pm$0.005 & 101.1\% & 0.742$\pm$0.005 & 85.6\% & 0.376$\pm$0.082 & 0.132$\pm$0.041 & 0.685$\pm$0.008 \\
PAU        & & & & 0.830$\pm$0.004 & 95.7\%  & 0.755$\pm$0.005 & 91.0\% & 0.405$\pm$0.051 & 0.133$\pm$0.023 & 0.699$\pm$0.009 \\
Prelu      & & & & Failed &  Failed & Failed & Failed & 0.368$\pm$0.076 & 0.135$\pm$0.043 & 0.700$\pm$0.007 \\
\midrule
Linear     & S & & & 0.861$\pm$0.004 & 103.6\% & 0.756$\pm$0.004 & 87.8\% & 0.079$\pm$0.018 & 0.021$\pm$0.021 & 0.235$\pm$0.006 \\
Tanhshrink & S & & & Failed &  Failed & Failed & Failed & 0.230$\pm$0.058 & 0.071$\pm$0.021 & 0.593$\pm$0.008 \\
ReLU       & & Z & & 0.709$\pm$0.003 & 76.6\%  & 0.648$\pm$0.006 & 91.3\% & 0.412$\pm$0.054 & 0.158$\pm$0.027 & 0.700$\pm$0.005 \\
Gelu       & & & A & Failed &  Failed & Failed & Failed & 0.396$\pm$0.074 & 0.155$\pm$0.047 & \textbf{0.735$\pm$0.007} \\
Silu       & & & A & Failed &  Failed & Failed & Failed & 0.394$\pm$0.077 & 0.158$\pm$0.045 & 0.730$\pm$0.009 \\
Selu       & & & A & 0.844$\pm$0.003 & 93.2\%  & 0.781$\pm$0.005 & 92.5\% & 0.381$\pm$0.069 & 0.130$\pm$0.038 & 0.641$\pm$0.006 \\
elu        & & & A & 0.855$\pm$0.003 & 96.4\% & 0.806$\pm$0.004 & 94.2\% & 0.360$\pm$0.063 & 0.132$\pm$0.036 & 0.641$\pm$0.007 \\
Celu       & & & A & 0.858$\pm$0.004 & 97.1\% & 0.809$\pm$0.005 & 94.3\% & 0.359$\pm$0.071 & 0.131$\pm$0.040 & 0.695$\pm$0.008 \\
\midrule
ReLUDown   & S & Z & & \textbf{0.882$\pm$0.003} & 101.3\% & 0.797$\pm$0.004 & 90.4\% & 0.416$\pm$0.053 & 0.153$\pm$0.028 & 0.703$\pm$0.002 \\
Relu6      & S & Z & & 0.829$\pm$0.008 & 88.3\% & 0.778$\pm$0.007 & 93.8\% & 0.424$\pm$0.087 & 0.163$\pm$0.052 & 0.701$\pm$0.028 \\
hardshrink & S & Z & & Failed &  Failed & Failed & Failed & 0.254$\pm$0.061 & 0.066$\pm$0.019 & 0.222$\pm$0.003 \\
Tanh       & S & & A & 0.749$\pm$0.002 & 103.1\% & 0.714$\pm$0.004 & 95.3\% & 0.263$\pm$0.026 & 0.085$\pm$0.015 & 0.369$\pm$0.006 \\
Sigmoid    & S & & A & Failed &  Failed & Failed & Failed & 0.246$\pm$0.032 & 0.086$\pm$0.011 & 0.237$\pm$0.006 \\
Elephant   & S & & A & Failed &  Failed & Failed & Failed & 0.373$\pm$0.034 & 0.142$\pm$0.018 & 0.183$\pm$0.014 \\
BRelu      & & Z & A & 0.615$\pm$0.003 & 62.5\%  & 0.580$\pm$0.005 & 94.3\% & 0.370$\pm$0.031 & 0.149$\pm$0.012 & 0.696$\pm$0.010 \\
\midrule
\textbf{SZA; $\alpha$=1, d=-3} & S & Z & A & 0.867$\pm$0.003 & \textbf{107.1\%} & \textbf{0.838$\pm$0.004} & \textbf{96.7\%} & \textbf{0.425$\pm$0.054} & 0.169$\pm$0.031 & 0.710$\pm$0.004 \\
\textbf{SZA; $\alpha$=3, d=-1} & S & Z & A & 0.$\pm$0. & \% & 0.$\pm$0. & \% &0.$\pm$0. & 0.$\pm$0. & $\pm$ \\
\textbf{SZA; $\alpha$=3, d=-1} & S & Z & A & 0.$\pm$0. & \% & 0.$\pm$0. & \% &0.$\pm$0. & 0.$\pm$0. & $\pm$ \\
\textbf{SZA; $\alpha$=3, d=-1} & S & Z & A & 0.$\pm$0. & \% & 0.$\pm$0. & \% &0.$\pm$0. & 0.$\pm$0. & $\pm$ \\

\bottomrule
\end{tabular}%
}
\end{center}
\end{table*}
\section{Results}
\subsection{Training Time}
\begin{table}[H]
\caption{Relative training-time differences (\%) with respect to ReLU. Positive values indicate increased training time, whereas negative values indicate reduced training time.}
\label{tab:trainingtime}
\small
\setlength{\tabcolsep}{5pt}
\begin{tabular}{lc|lc}
\toprule
\textbf{Activation} & \textbf{$\Delta$ Time (\%)} &
\textbf{Activation} & \textbf{$\Delta$ Time (\%)} \\
\midrule
Leaky ReLU & $+8$   & elu        & $+17$  \\
RReLU      & $+21$ & celu       & $+22$  \\
PAU        & $+60$ & ReLUDown   & $+20$    \\
Prelu      & $+23$  & Relu6      & $+8$   \\
Linear     & $-1$   & Hardshrink & $+5$   \\
Tanhshrink & $+21$  & Tanh       & $+13$  \\
ReLU       & $0$    & Sigmoid    & $+5$   \\
Gelu       & $+10$  & Elephant   & $+23$    \\
Silu       & $+9$   & BReLU      & $+28$  \\
SELU       & $+17$  & SZA        & $+29$    \\

\bottomrule
\end{tabular}
\end{table}
Table~\ref{tab:trainingtime} compares the relative training-time overhead of all AFs against ReLU, which serves as the baseline. The results show substantial variation in computational cost across AFs. Linear is the only function that reduces training time, by 1\%, while ReLU introduces no additional overhead. Hardshrink and Sigmoid have the lowest overhead among the remaining functions, at 5\%, followed by Leaky ReLU and ReLU6 at 8\%, SiLU at 9\%, and GELU at 10\%. Tanh adds 13\%, while ELU and SELU each increase training time by 17\%. ReLUDown incurs a 20\% increase, and RReLU and Tanhshrink each add 21\%. CELU follows at 22\%, while PReLU and Elephant both increase training time by 23\%. BReLU has a higher overhead of 28\%, and SZA adds 29\%. PAU incurs the largest increase, at 60\%, making it considerably more expensive to train than the other AFs. Overall, SZA falls toward the higher end of the range but remains well below PAU, highlighting the computational cost associated with its design relative to the ReLU baseline.
\newpage
\subsection{Stability and Plasticity}
\paragraph{Results.}
Table~\ref{tab:combined} reports plasticity and stability across the three benchmarks. Our proposed activation, SZA, achieves the best overall trade-off between the two. On Continual ImageNet, it obtains the highest stability ($0.838$) and the highest relative stability ($96.7\%$), outperforming the strongest baselines, CELU ($0.809$) and ELU ($0.806$). It also achieves the highest relative plasticity ($107.1\%$), which means that its ability to learn new tasks does not degrade, and even slightly improves, over the course of training. In terms of absolute plasticity, SZA ($0.867$) is on par with RReLU ($0.867$) and second only to ReLUDown ($0.882$). However, ReLUDown is clearly less stable ($0.797$) and has a lower relative stability ($90.4\%$). On DN4IL, SZA reaches the highest plasticity ($0.425$), with a stability ($0.160$) comparable to the best baselines (ReLU6: $0.163$, ReLU: $0.158$). On CIFAR-100, SZA obtains a plasticity of $0.710$, which is competitive with the best-performing functions. Only GELU ($0.735$) and SiLU ($0.730$) are higher, and both fail entirely on Continual ImageNet.

The results show that no single property is sufficient. Functions with only the S property, such as Linear and Tanhshrink, either lose plasticity or fail to generalize across benchmarks. Linear collapses on DN4IL ($0.079$) and CIFAR-100 ($0.235$), while Tanhshrink fails on Continual ImageNet. Functions with only the Z property show a similar pattern: ReLU has low plasticity on Continual ImageNet ($0.709$, $76.6\%$ relative plasticity), and BReLU degrades even further ($0.615$, $62.5\%$). Functions with the A property alone (SELU, ELU, CELU) are fairly stable ($0.781$ to $0.809$), but their plasticity is lower than that of SZA, particularly on CIFAR-100 ($0.641$ to $0.695$). Combining two properties helps but does not close the gap. ReLUDown (S+Z) improves plasticity on Continual ImageNet but remains less stable than SZA, and ReLU6 (S+Z) has a lower relative plasticity ($88.3\%$) and a higher variance on CIFAR-100. Tanh (S+A) is relatively stable ($95.3\%$ relative stability), but its absolute plasticity is low on all benchmarks ($0.749$, $0.263$, and $0.369$).

Many AFs fail to train over many epochs(Continual ImageNet), namely PReLU, Tanhshrink, GELU, SiLU, Hardshrink, Sigmoid, and Elephant. In contrast, SZA trains reliably on all three benchmarks. Taken together, these results indicate that combining all three properties (S, Z, and A) yields both high plasticity and high stability, which none of the other AFs achieve simultaneously, while some AFs are more performant than in CL settings with lower epoch counts, they fail in longer time horizons making them unsuitable for CL.
\newpage

\subsection{Preactivations and Sparsity}
\begin{figure}[h]
    \centering
    \includegraphics[width=1\linewidth]{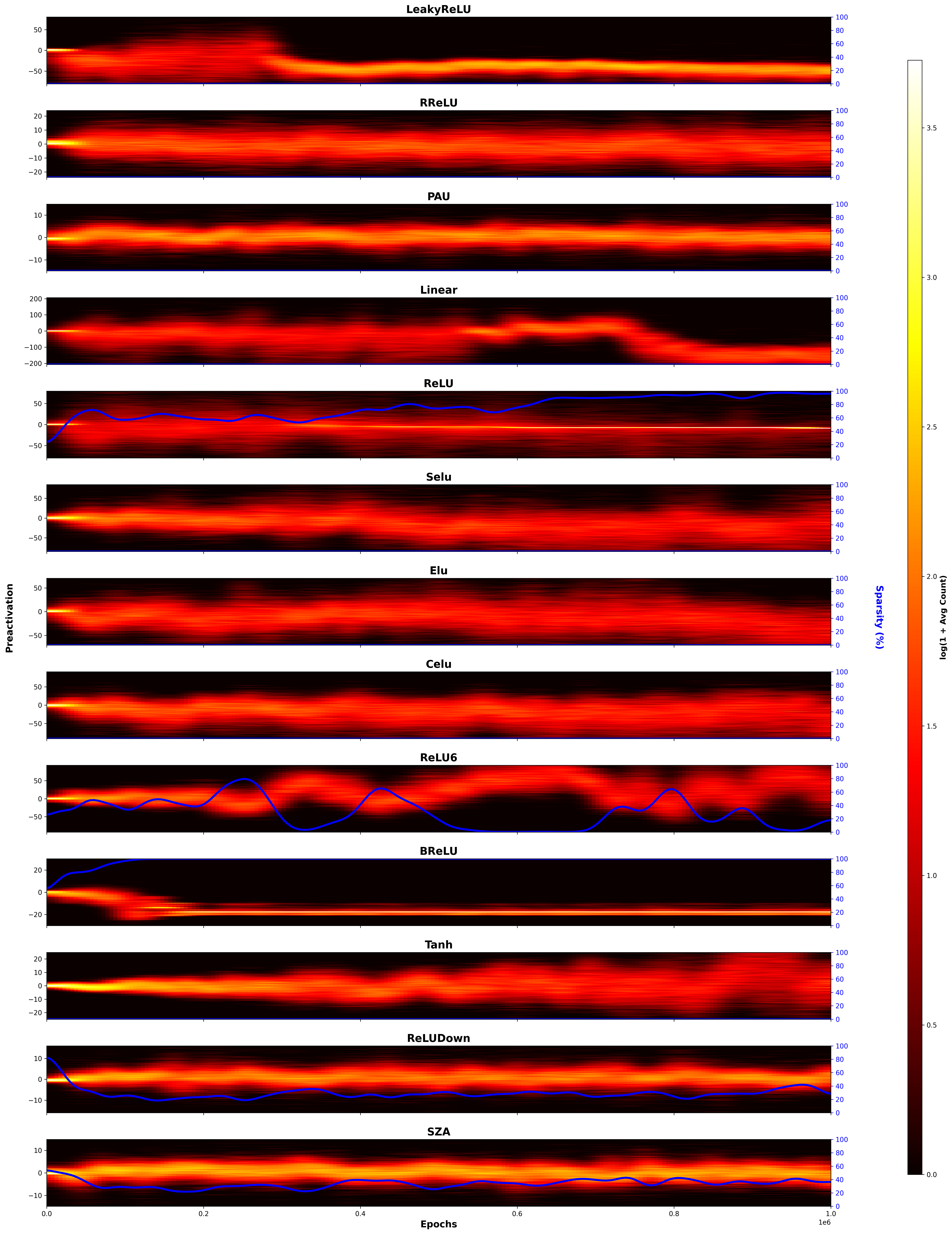}
    \caption{\textbf{Evolution of the preactivation distribution(red-yellow) and sparsity(blue) over 1e6 Epochs} for  Leaky ReLU, ReLU, BReLU, Tanh, ReLUDown, and SZA.}
    \label{preactsappendix}
\end{figure}

The Figure \ref{preactsappendix} illustrates the evolution of preactivation distributions and sparsity across training epochs for different activation functions. The heatmaps represent the distribution of preactivation values, with brighter regions indicating a higher concentration of activations. The blue curves show the evolution of sparsity as a percentage, plotted against the right-hand axis. The results highlight substantial differences in how activation functions shape preactivation distributions and influence the proportion of inactive neurons throughout training.

LeakyReLU exhibits an initially broad preactivation distribution that gradually concentrates toward negative values, eventually linearizing in the negative regime. Its nonzero negative slope allows negative inputs to contribute to the output rather than being completely suppressed. RReLU maintains a more diffuse distribution centered approximately around zero, with fluctuations in its spread throughout training. PAU, in contrast, exhibits a relatively stable and oscillatory pattern, with preactivations remaining concentrated near zero. This suggests that its learned polynomial form maintains a comparatively consistent activation structure.

The Linear activation displays a much broader range of preactivation values, followed by a pronounced shift toward negative values during the later stages of training. This suggests the development of a strong negative bias in the network's internal representations. ReLU shows a progressive broadening of the preactivation distribution, accompanied by a substantial increase in sparsity, which eventually approaches 90–100\%. This behavior is consistent with an increasing proportion of negative preactivations being mapped to zero(dormant neurons). SELU, ELU, and CELU exhibit similar trends, with distributions gradually shifting toward negative values while retaining a relatively broad spread. However, because these functions allow negative inputs to produce nonzero outputs, negative preactivations do not correspond to inactive neurons.

ReLU6, being a symmetric AF with a zero encoding, displays particularly pronounced fluctuations in both its preactivation distribution and sparsity, we hypothesize it is due to the abrupt change to the zero gradient at its both tails leading low stability of the preactivations. Its sparsity curve oscillates considerably, at times reaching very high levels, suggesting substantial changes in the proportion of inactive units during training, this is . BReLU exhibits a rapid shift toward negative preactivation values early in training, followed by concentration within a narrow negative range. Its sparsity simultaneously rises and remains close to 100\% for most of training, indicating that many units may become persistently inactive. Tanh maintains a distribution centered relatively close to zero, with increasing variability toward later epochs.

Finally, ReLUDown maintains a relatively stable preactivation distribution near zero, with modest fluctuations throughout training. Its sparsity decreases rapidly at the beginning and remains stable. SZA exhibits a similarly compact distribution. Its sparsity also decreases during the early stages before stabilizing, suggesting comparatively consistent activation behavior.

Overall, the results highlight a relationship between activation-function design, preactivation shifts, and sparsity. Functions that suppress negative inputs, such as ReLU and BReLU, can exhibit increasing sparsity when preactivations shift toward negative values. Conversely, LeakyReLU, ELU, SELU, and CELU allow negative inputs to contribute to their outputs, reducing the direct correspondence between negative preactivations and inactive neurons. PAU and Tanh exhibit comparatively structured distributions, whereas ReLU6 shows substantial fluctuations in sparsity.

\newcommand{\gridscale}{0.9}
\newcommand{\cellh}{\dimexpr\gridscale\dimexpr(\textheight-2.2cm)/6\relax\relax}
\newcommand{\cellw}{\dimexpr\gridscale\dimexpr\linewidth/4\relax\relax}
\newcommand{\af}[1]{\includegraphics[width=\cellw,height=\cellh,keepaspectratio]{Figures/AF/#1.png}}
\newpage
\section{Activation Functions}
\begin{strip}
  \centering
  \setlength{\tabcolsep}{0pt}
  \renewcommand{\arraystretch}{1}
  \begin{tabular}{@{}cccc@{}}
    \af{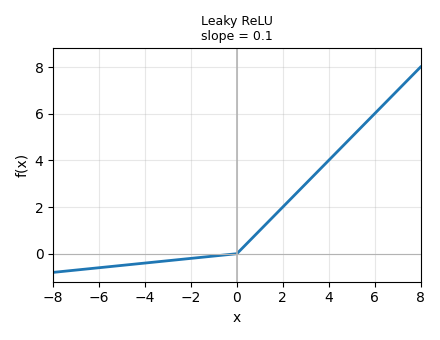}       & \af{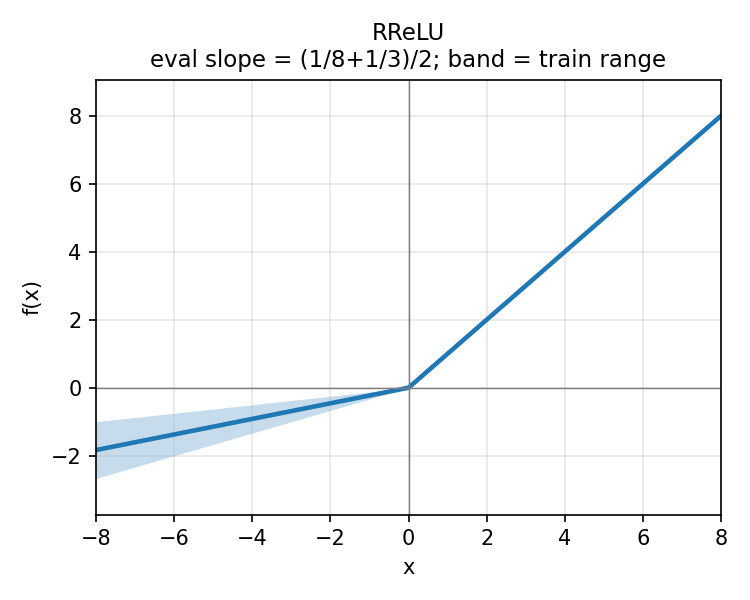}   & \af{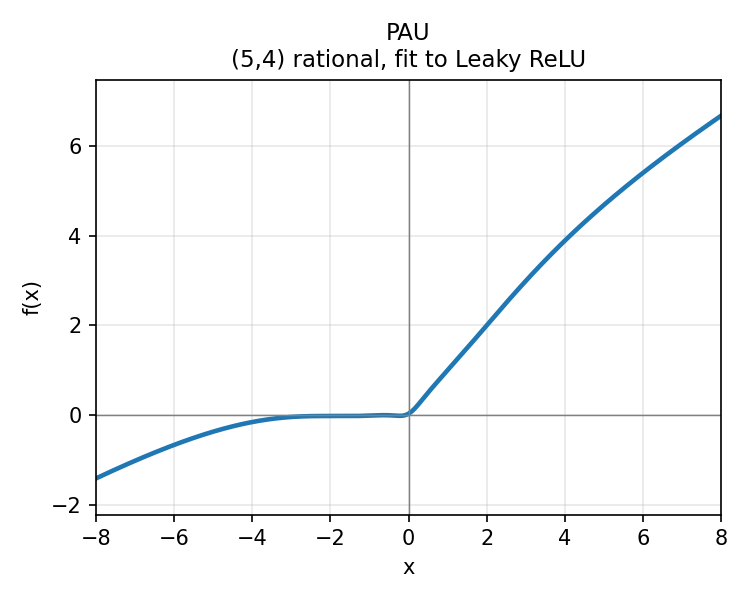}      & \af{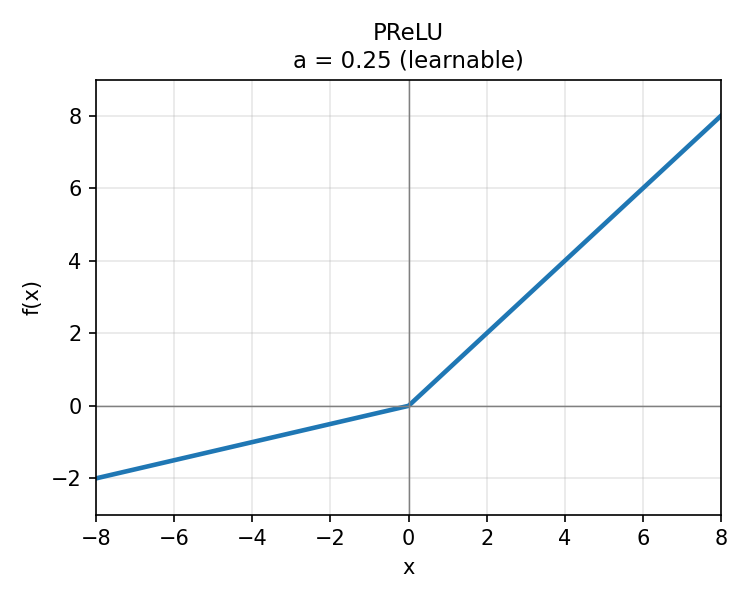} \\
    \af{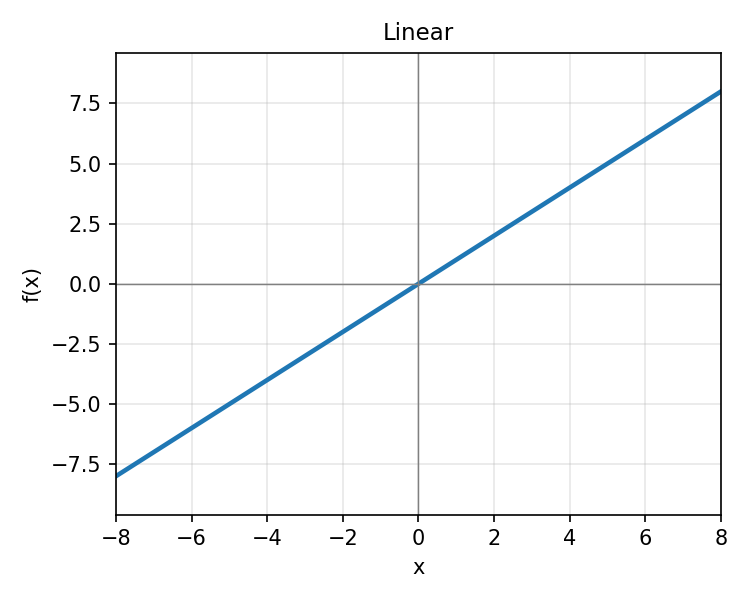} & \af{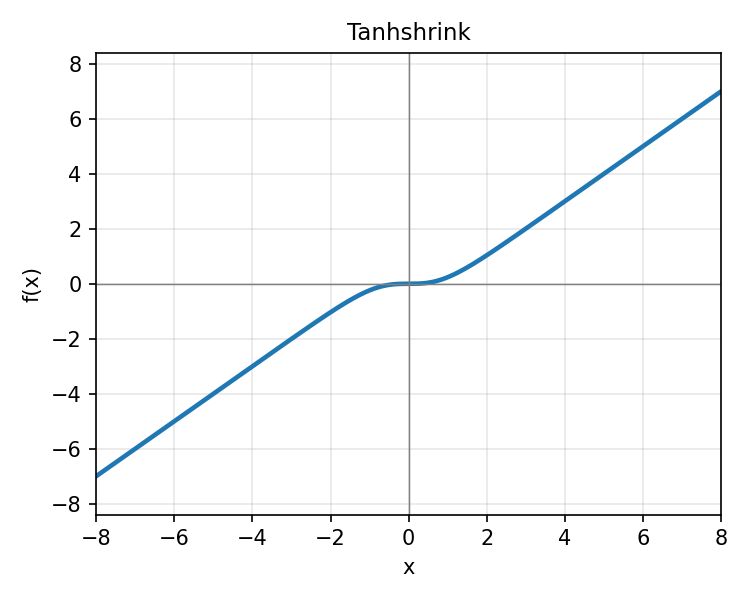}     & \af{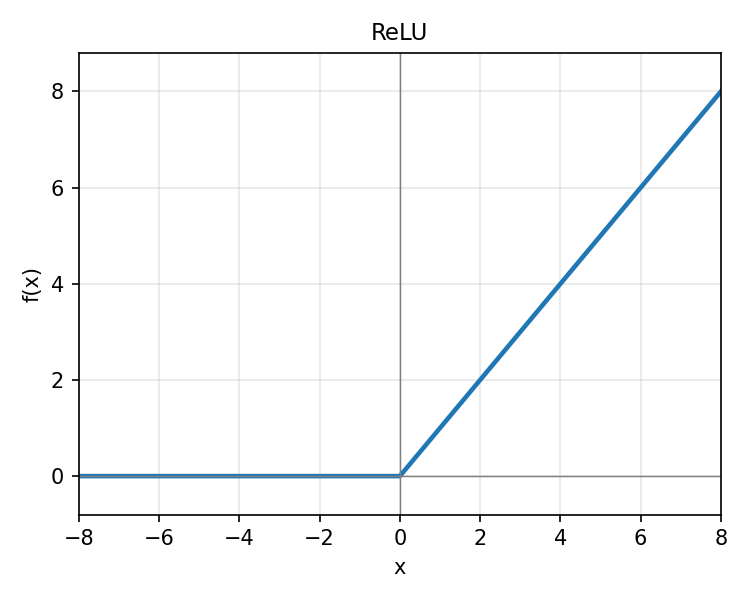} & \af{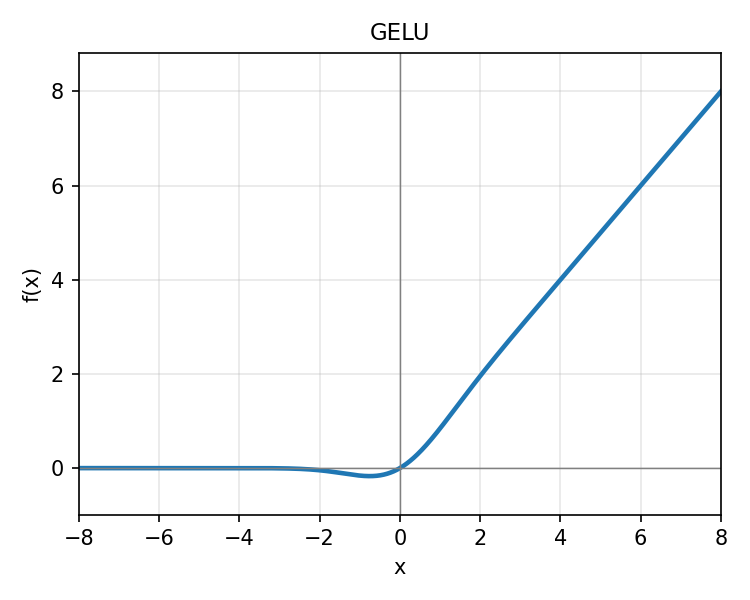} \\
    \af{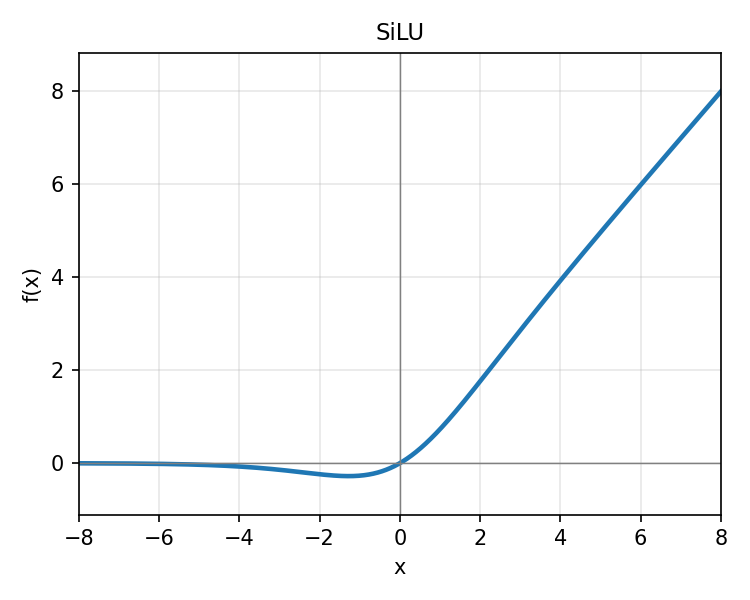}    & \af{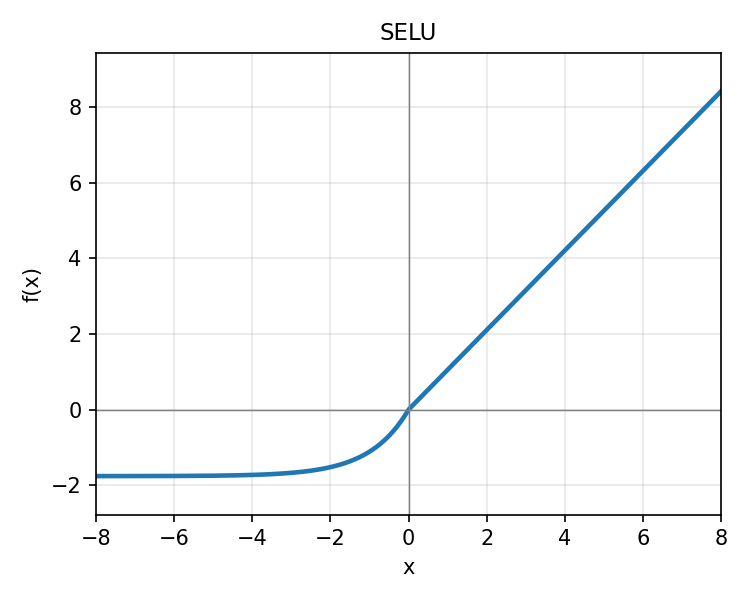}       & \af{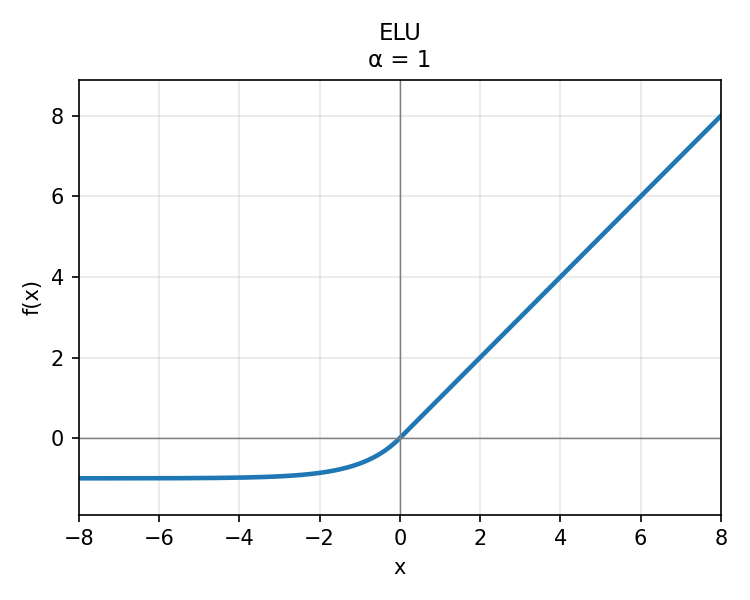}   & \af{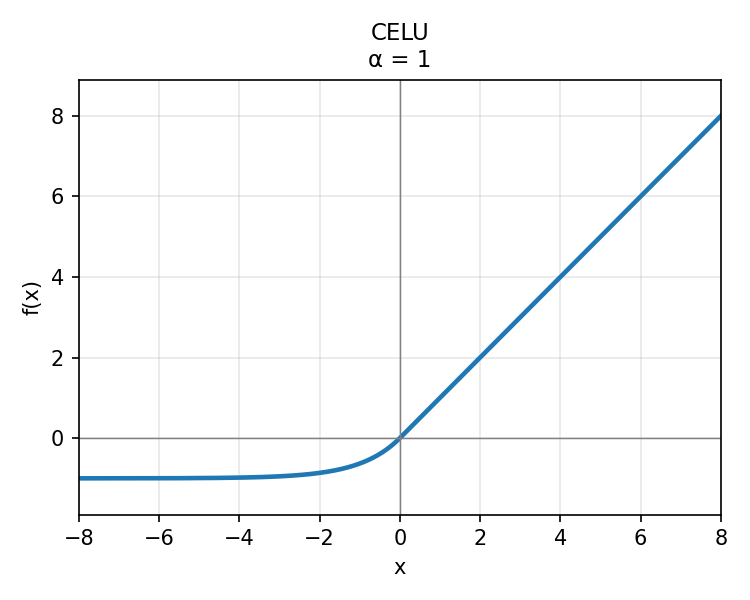} \\
    \af{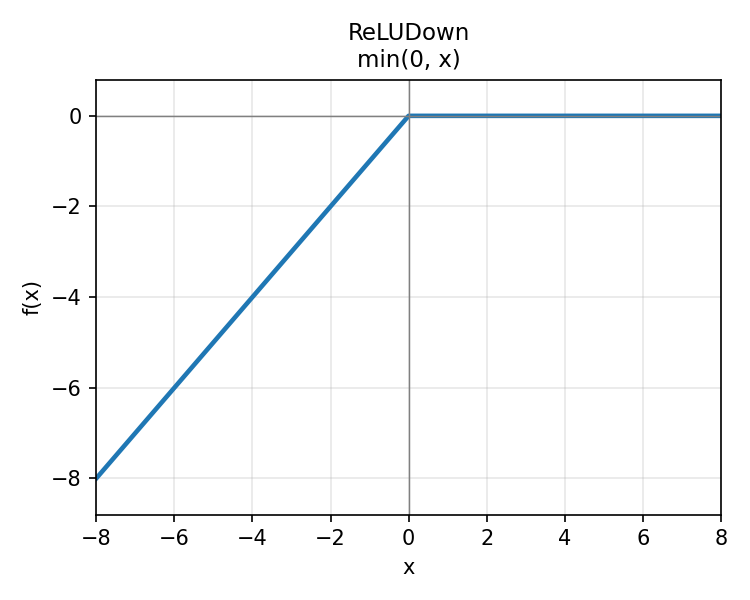}       & \af{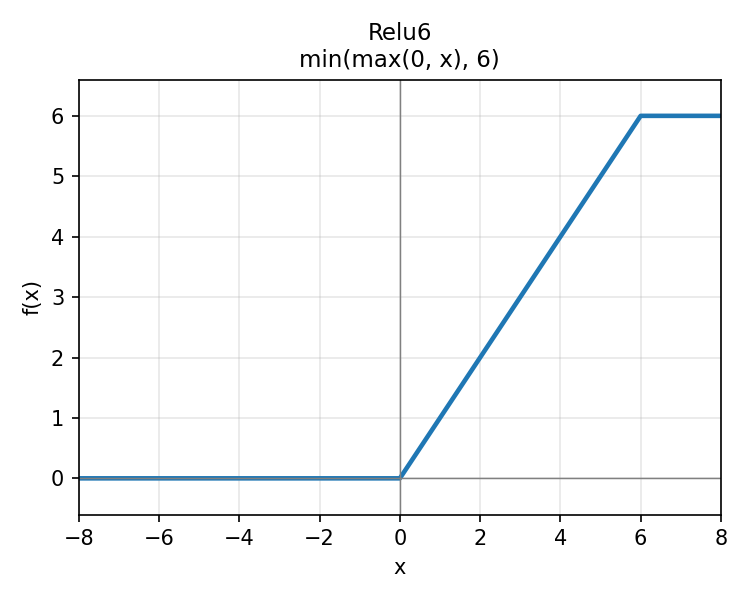}       & \af{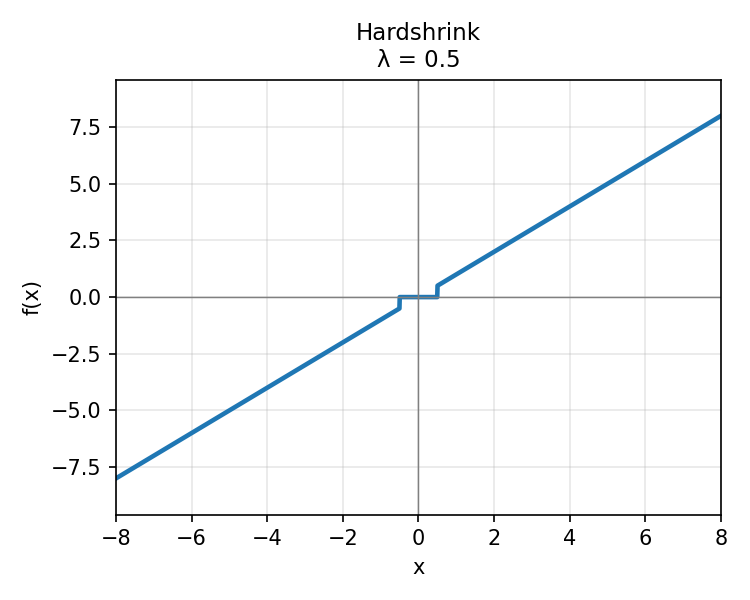}       & \af{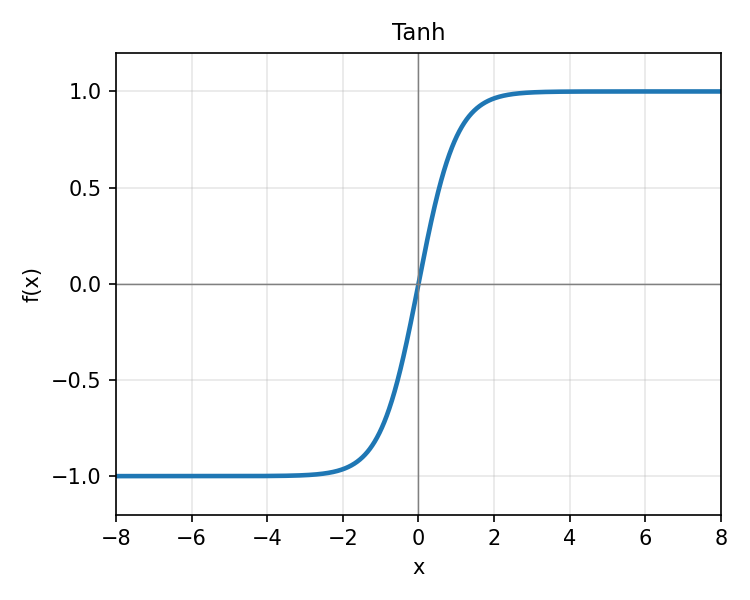} \\
    \af{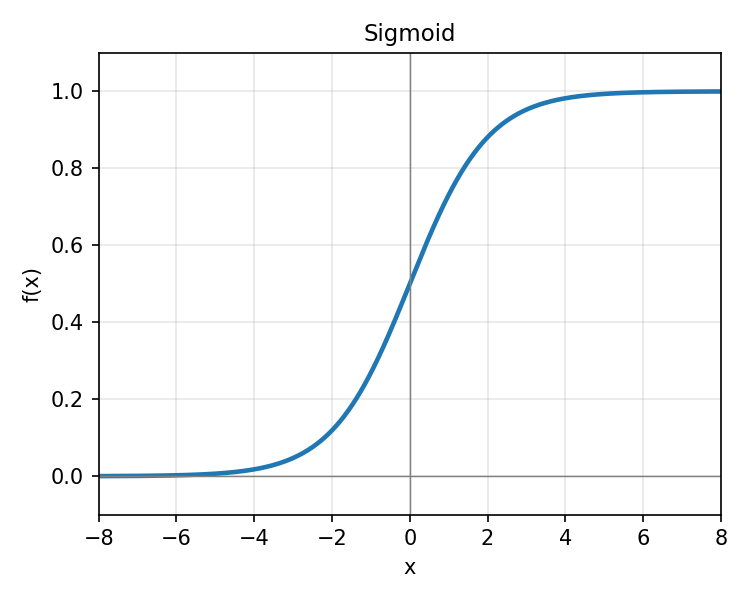}        & \af{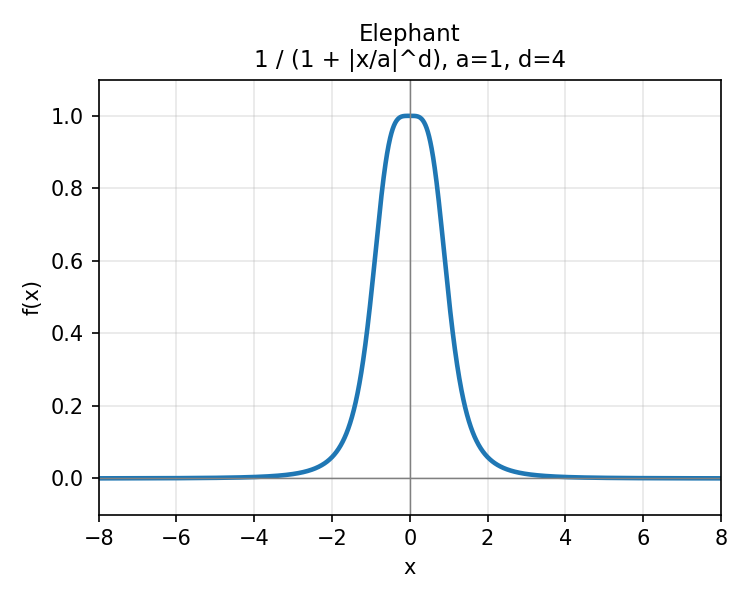}       & \af{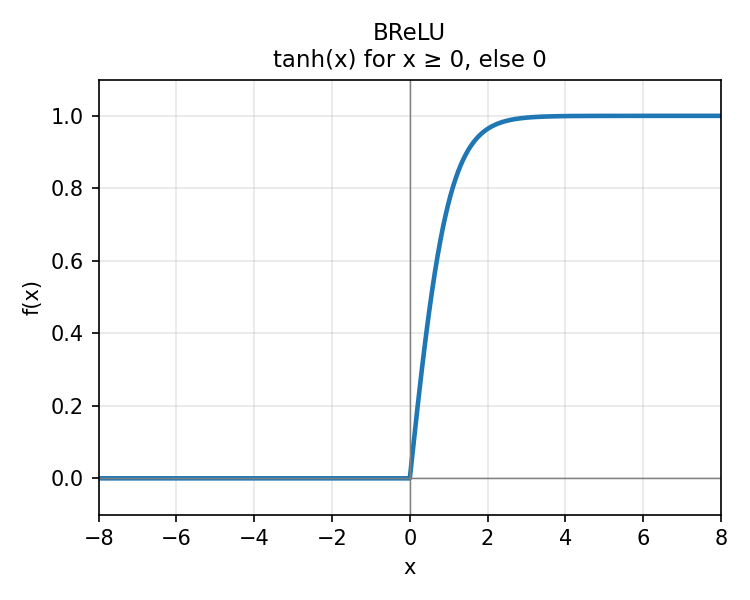}        &\af{SZA}  \\
  \end{tabular}
  \captionof{figure}{Activation functions.}
  \label{fig:activations}
\end{strip}


\end{document}